\documentclass[letterpaper, 10 pt, conference]{ieeeconf}  

\IEEEoverridecommandlockouts                              

\title{\LARGE \bf
Towards a Procedural Gastrointestinal Tract Simulator for
Surgical Autonomy
}

\usepackage[T1]{fontenc}
 \usepackage{graphicx}

\author{Anmol Gupta$^{1}$, Prabin Kumar Rath$^{1}$, 
Morteza Ghiyasi Varzaghan$^{2}$, Nakul Gopalan$^{1}$, Hamid Marvi$^{2}$
\thanks{$^{1}$School of Computation and Augmented Intelligence, ASU, Tempe
        {\tt\small \{anmolgupta, prath4, ng\}}@asu.edu}%
\thanks{$^{2}$School for Engineering of Matter, Transport and Energy, ASU, Tempe
        {\tt\small \{mghiyasi ,hmarvi\}}@asu.edu}}%

\usepackage{xcolor}

\begin{document}

\maketitle
\thispagestyle{empty}
\pagestyle{empty}

\begin{abstract}

Developing autonomous medical systems requires realistic data, yet collecting diverse, well-annotated in vivo data is challenging because human anatomy varies widely across patients and physiological conditions. To address this gap, we present a realistic gastrointestinal (GI) tract simulator that reproduces key visual and geometric properties of endoscopic environments. Our current simulation models the GI tract with tumor-like lesions and supports the controlled generation of scenes to evaluate perception algorithms. As an initial demonstration, we use the simulator to study monocular depth estimation in clinically relevant settings. We evaluate both zero-shot depth prediction and fine-tuned models trained on simulated data, highlighting how simulation can provide scalable supervision and controlled experimental variation. This work aims to support the safer development and validation of medical autonomy by providing a reproducible platform to test perception methods before deployment in real-world clinical environments.

\end{abstract}

\section{INTRODUCTION}

Autonomous and assistive endoscopy requires reliable perception in a visually complex, deformable, patient-specific environment. During procedures, the endoscope observes a narrow, changing field of view shaped by tissue deformation, lumen collapse, fluids, specular reflections, nonuniform illumination, and camera motion. Procedural autonomy requires depth and pose estimation, visual odometry, and SLAM, yet developing and validating these systems requires large-scale data that capture GI anatomical and procedural variability.

A central obstacle is the scarcity of calibrated ground-truth data. Dense depth, camera poses, and three-dimensional reconstructions are difficult to obtain during in vivo endoscopy. Public resources partially address this limitation: SCARED\cite{allan2021scared} provides structured-light depth data from porcine cadavers; C3VD\cite{bobrow2023c3vd} provides colonoscope videos with geometry-derived labels from physical colon models; and SimCol3D\cite{rau2024simcol3d} provides rendered RGB, depth, and pose data from three CT-derived colon anatomies. Procedural generation has also been explored for colonoscopy model training \cite{dowrick2023procedural}.
These resources are valuable but have largely fixed data distributions. SCARED and C3VD are acquisition datasets, while SimCol3D is based on a few anatomies and a predefined rendering pipeline. They therefore offer limited independent control over anatomy, lesions, illumination, optics, and camera trajectories. A configurable simulator complements them by enabling scalable, precisely labeled data generation across these factors.

We introduce a configurable, MuJoCo-based generative gastrointestinal simulation benchmark for endoscopic flythroughs with dense metric supervision. Each scene is defined by a JSON configuration controlling anatomy, wall appearance, lesion number and composition, lesion location and scale, camera trajectory, and illumination. This enables controlled variation in anatomical shape, lumen scale, lesion prevalence, photometric conditions, and navigation difficulty.

Although the simulator is designed as a general-purpose environment for endoscopic perception and procedural autonomy, this work focuses on metric depth estimation as an initial test case. We use depth estimation to assess whether the generated images and geometric annotations provide a useful basis for supervised learning and sim-to-real analysis. The photometric model is calibrated to endoscopic references using tissue color ratios, dual fiber-optic-style illumination, and an endoscope-inspired camera with a circular image mask. Each sequence includes RGB video, metric depth, camera intrinsics, poses, and segmentation masks. We evaluate monocular depth estimation in zero-shot and fine-tuned settings, demonstrating the simulator as a controlled benchmark while leaving applications such as pose estimation, lesion understanding, and autonomous navigation for future study.

\section{METHOD}

We implement a configurable colon-simulation pipeline in MuJoCo that generates endoscopic fly-throughs with aligned RGB images, metric depth, camera poses, segmentation masks, and scene metadata. A JSON scene configuration defines a complete generation recipe, including colon anatomy, wall texture, zero to two tumors, tumor locations and scales, camera motion, and lighting parameters. This separation makes the system a simulator rather than a fixed dataset. 

Colon anatomy is represented by a centerline and lumen-radius field shared across mesh construction, tumor attachment, and collision handling. We use procedurally generated 3D shapes with multiple bends, designed to approximate the depth characteristics of real endoscopic datasets rather than the exact anatomy of the GI tract, which we leave to future work. Lumen and serosa meshes are swept from this representation, while a separate collision shell preserves a navigable interior in MuJoCo.

Tumors are modeled as independent 3D meshes reconstructed from a real tumor scan using SAM 3D Objects. Each lesion is attached to the wall using a local frame defined by centerline arclength and circumferential position, preserving wall geometry and folds. Tumor size is constrained by the local lumen radius, while multi-lesion scenes use geometry-aware rejection sampling to prevent footprint overlap. Wall and tumor textures are derived from real endoscopic imagery.

The endoscope camera is represented as a dynamic body welded to a motion-capture guide. The guide advances along the centerline at constant arclength speed, while camera poses are read from the simulated physics state rather than assumed from the commanded trajectory. To model hand tremor, we superimpose multiple sinusoidal lateral and roll perturbations on the nominal motion. Together, constant-speed centerline traversal and multi-frequency lateral and roll perturbations produce smooth, physically plausible endoscope motion with realistic camera jitter.

To improve photometric realism, tissue color is calibrated using red--green and green--blue ratios from real endoscopic images. Illumination uses two neutral-temperature spotlights approximating colonoscope fiber-optic light guides, with angular falloff and a circular endoscopic mask. Spotlight intensity is sampled within $\pm 10\%$ of its nominal value for each scene. Each run outputs RGB video, metric depth, camera intrinsics, and poses in OpenCV convention, segmentation, and collision diagnostics. We validate depth labels by back-projecting rendered depth against the analytic lumen surface, ensuring geometrically consistent supervision.

\begin{figure}[t]
\centering
\includegraphics[width=0.35\linewidth]{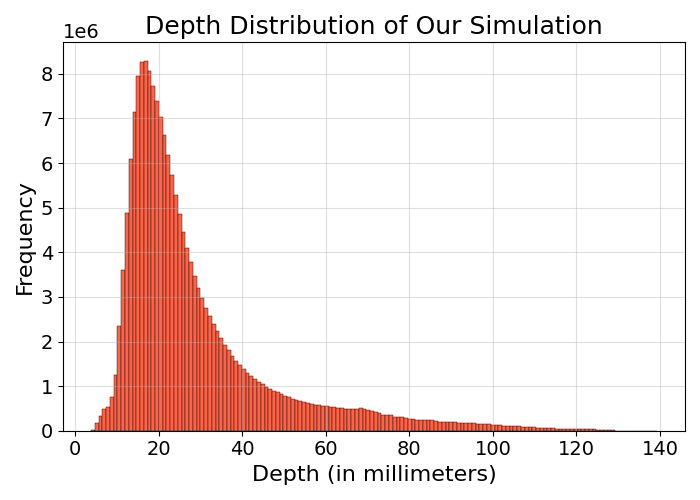}
\includegraphics[width=0.31\linewidth]{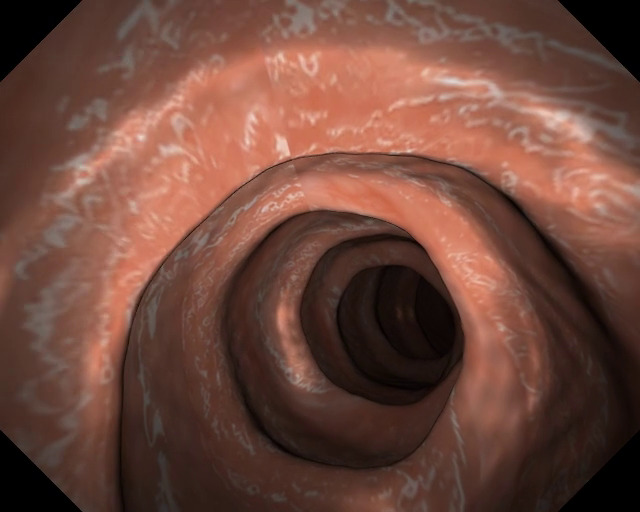}
\includegraphics[width=0.31\linewidth]{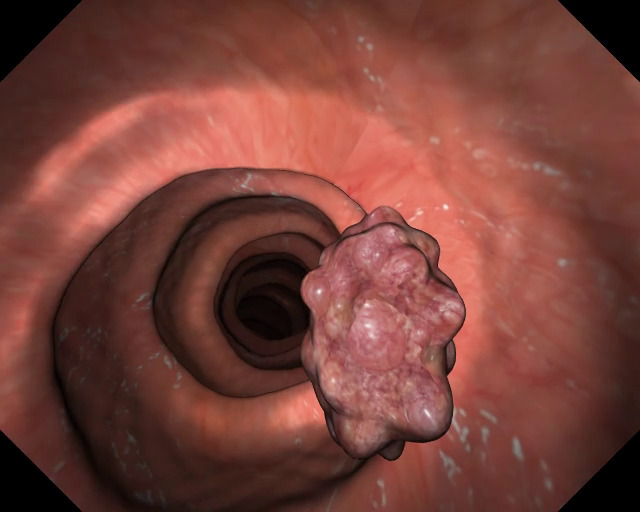}
\caption{Left: Depth distribution of the simulated GI tract. Center: Rendered scene with wall texture A. Right: Rendered scene with wall texture B containing a tumor. All rendered scenes use the same camera and lighting; only the scene configuration varies.}
\vspace{-3mm}
\label{fig:scenes}
\end{figure}

\begin{figure}[t]
\centering
\includegraphics[width=0.40\linewidth]{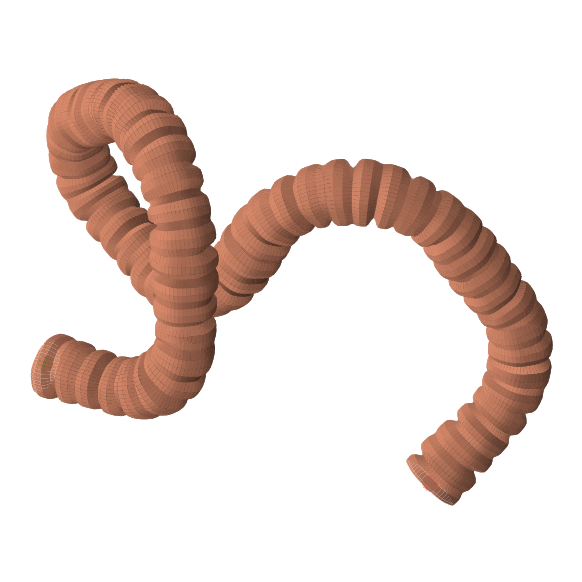}
\includegraphics[width=0.40\linewidth]{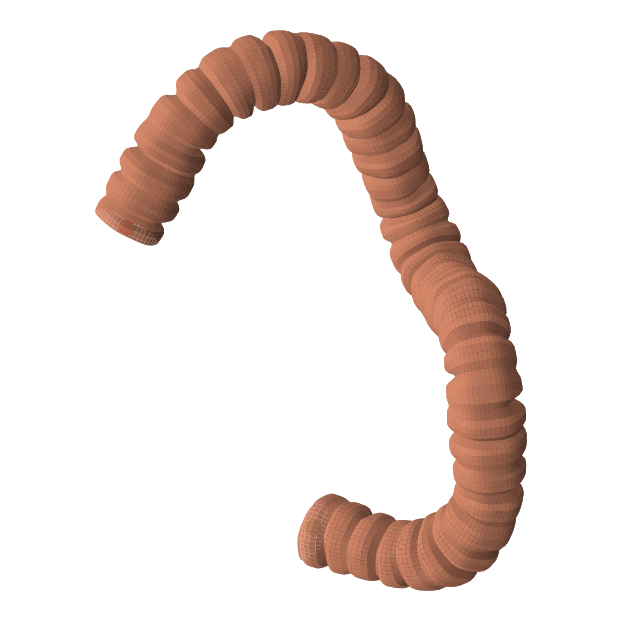}
\vspace{-3mm}
\caption{Two of the five procedurally generated 3-D colon shapes used across the dataset (left: 6 bends, 1232 mm; right: 4 bends, 814 mm), each validated for self-intersection and scope clearance before use.}
\vspace{-5mm}
\label{fig:shapes}
\end{figure}

Fig.~\ref{fig:scenes} shows two representative simulated scenes with different wall textures, one with a tumor and one without. The depth distribution closely matches that of real endoscopic datasets~\cite{shao2026depth}. Fig.~\ref{fig:shapes} shows two of the five procedurally generated colon geometries used in the dataset. Each geometry is built from an independently sampled 3-D centerline and checked for self-intersections. Anatomy, texture, and lesion presence can be varied independently through the scene configuration.

\section{EXPERIMENTS}

\begin{figure*}[t]
\centering
\includegraphics[width=0.97\textwidth]{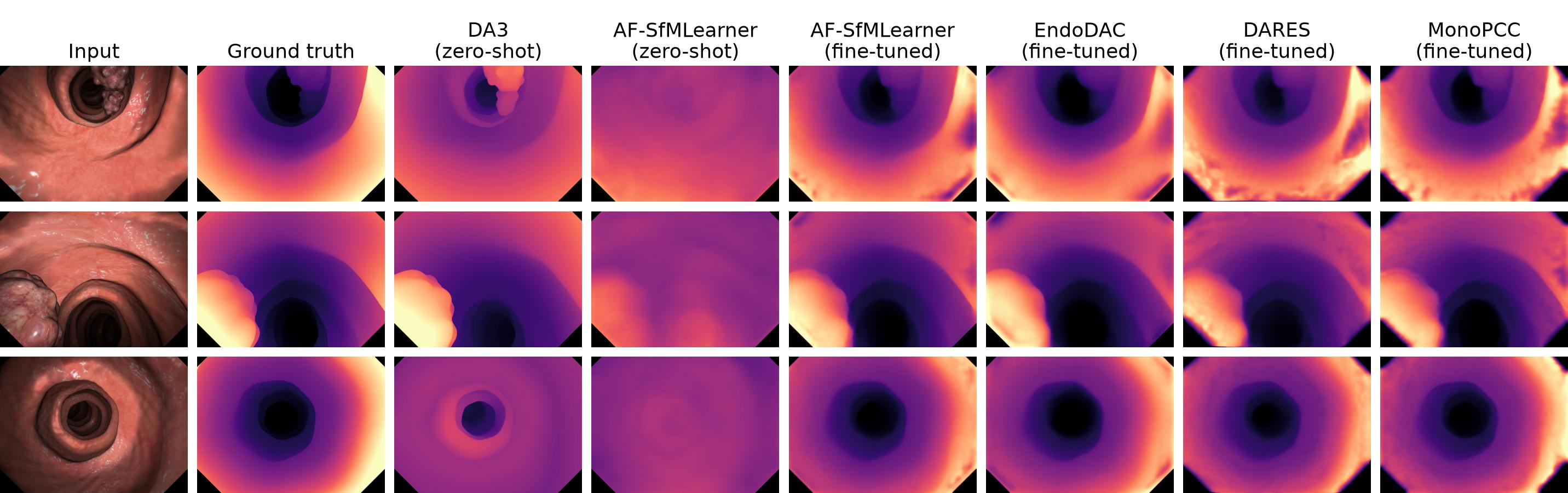}
\caption{Three representative test frames, with tumors present in the top two rows. From left to right: input, ground-truth depth, the best zero-shot model, AF-SfMLearner before and after fine-tuning, and the remaining fine-tuned baselines. Inverse depth in magma, normalized per frame from the ground truth.}
\vspace{-5mm}
\label{fig:qual}
\end{figure*}

To evaluate the simulator as a platform for endoscopic perception, we use monocular depth estimation as an initial test case. We assess zero-shot performance and adaptation using simulator-generated data. Our dataset includes 48,240 training images with dense metric depth annotations spanning 4–145 mm, and a separate test set of 2,400 images.


\textbf{Baselines.} We evaluate nine monocular depth estimators in two groups. Depth Anything v1 and v2 (ViT-L)~\cite{yang2024depthanything,yang2024depthanythingv2}, Depth Anything 3 (DA3MONO-L)~\cite{depthanything3}, and YOLO26-Depth (x)~\cite{yolo26} are general-purpose models trained on natural images with depth supervision and evaluated in a zero-shot setting. AF-SfMLearner~\cite{shao2022afsfmlearner}, EndoDAC~\cite{cui2024endodac}, DARES~\cite{dares2024}, Endo-FASt3r~\cite{endofast3r2025}, and MonoPCC~\cite{monopcc} are self-supervised endoscopic methods that we evaluate on their published SCARED~\cite{allan2021scared} checkpoints, zero-shot, and also fine-tune them on our training split.

\textbf{Metrics.} We report Absolute Relative error (Abs Rel), Squared Relative error (Sq Rel), Root mean squared error (RMSE), and $\delta$<1.25, computed in millimeters over the valid pixels of each frame and averaged over frames, following~\cite{eigen2014depth}. Most baselines predict relative depth, so each prediction is aligned with the ground truth via per-frame median scaling and clipped to $[1,150]$\, mm.

\textbf{Fine-tuning.} Each fine-tuned model starts from its pre-trained SCARED checkpoint and is trained using the baselines paper's published recipe: the original self-supervised loss and batch size, 20 epochs, learning rate $10^{-4}$ decayed at epoch 10. Training uses no depth labels, and the final-epoch checkpoint is evaluated on the above metrics. 

\section{RESULTS}

\begin{table}[t]
\caption{Zero-shot results on the test dataset. $\dagger$: pre-trained on natural images, all others pre-trained on the SCARED~\cite{allan2021scared} dataset. Depth in mm.}
\label{tab:zeroshot}
\centering
\footnotesize
\setlength{\tabcolsep}{3.5pt}
\begin{tabular}{lcccc}
\hline
Method & Abs Rel$\downarrow$ & Sq Rel$\downarrow$ & RMSE$\downarrow$ & $\delta{<}1.25\uparrow$ \\
\hline
Depth Anything 3$^\dagger$ & \textbf{0.160} & \textbf{1.546} & \textbf{8.702} & \textbf{0.738} \\
Depth Anything v2$^\dagger$ & 0.195 & 3.682 & 13.504 & 0.713 \\
Depth Anything v1$^\dagger$ & 0.202 & 3.501 & 13.407 & 0.692 \\
EndoDAC & 0.311 & 5.724 & 18.652 & 0.451 \\
DARES & 0.329 & 6.032 & 18.901 & 0.421 \\
Endo-FASt3r & 0.337 & 6.284 & 19.291 & 0.411 \\
MonoPCC & 0.361 & 6.616 & 19.336 & 0.385 \\
YOLO26-Depth$^\dagger$ & 0.386 & 7.142 & 19.569 & 0.366 \\
AF-SfMLearner & 0.392 & 7.358 & 19.901 & 0.358 \\
\hline
\end{tabular}
\end{table}

\begin{table}[t]
\caption{Results after self-supervised fine-tuning on our synthetic training dataset. Depth in mm.}
\label{tab:finetuned}
\centering
\footnotesize
\setlength{\tabcolsep}{3.5pt}
\begin{tabular}{lcccc}
\hline
Method & Abs Rel$\downarrow$ & Sq Rel$\downarrow$ & RMSE$\downarrow$ & $\delta{<}1.25\uparrow$ \\
\hline
AF-SfMLearner & \textbf{0.075} & 1.030 & \textbf{4.993} & \textbf{0.951} \\
EndoDAC & 0.098 & \textbf{0.970} & 5.785 & 0.925 \\
DARES & 0.258 & 19.810 & 16.608 & 0.897 \\
MonoPCC & 0.263 & 22.215 & 16.636 & 0.917 \\
\hline
\end{tabular}
\end{table}

Table~\ref{tab:zeroshot} lists the zero-shot results. The three Depth Anything models transfer best, although none were trained on endoscopic datasets. Depth Anything 3 leads at 0.160 Abs Rel. The five SCARED pre-trained methods range from 0.31 to 0.39 because their checkpoints were trained on porcine laparoscopic scenes and do not generalize to a narrow simulated lumen. YOLO26-Depth returns a nearly constant map in the centimeter range, and a constant prediction already achieves about 0.33 Abs Rel under median scaling, which explains its position at the bottom of the table.

Fine-tuning improves every model (Table~\ref{tab:finetuned}), by different margins. AF-SfMLearner drops from 0.392 to 0.075 Abs Rel and EndoDAC from 0.311 to 0.098, overtaking the best zero-shot model. DARES and MonoPCC only reach about 0.26: high $\delta{<}1.25$ (0.90--0.92) with Sq Rel around 20, meaning most pixels are accurate, while a small proportion of pixels are far off, visible as bright near-wall artifacts in Fig.~\ref{fig:qual}. The figure illustrates both effects: in the zero-shot setting, Depth Anything 3 recovers the lumen and both tumors, while AF-SfMLearner produces an almost flat depth map. After fine-tuning, differences between the models are concentrated around the tumors and near the wall.

\vspace{-2mm}
\section{CONCLUSIONS}

We presented a configurable MuJoCo-based colon simulator that generates endoscopic fly-throughs with controllable anatomy, lesions, appearance, lighting, and camera motion, along with aligned geometric labels. Our depth estimation study demonstrates that the simulator enables scalable supervision and controlled evaluation, with strong zero-shot transfer from foundation models and further gains from self-supervised adaptation.

\textbf{Limitations.} The simulated distributions are not yet patient-grounded: procedurally sampled colon shapes do not capture full anatomical or physiological variability, and material properties are not calibrated to real tissue. The imaging model omits sensor noise, motion blur, lens distortion, fluids, and illumination artifacts. Future work will calibrate these parameters to real data and extend the simulator to pose estimation, lesion understanding, and autonomous navigation in GI and other endoluminal environments.







\bibliographystyle{IEEEtran}   
\bibliography{ref}

@article{allan2021scared,
  title   = {Stereo Correspondence and Reconstruction of Endoscopic Data Challenge},
  author  = {Allan, Max and McLeod, Jonathan and Wang, Congcong and others},
  journal = {arXiv preprint arXiv:2101.01133},
  year    = {2021}
}

@article{bobrow2023c3vd,
  title   = {Colonoscopy 3D Video Dataset with Paired Depth from 2D--3D Registration},
  author  = {Bobrow, Taylor L. and Golhar, Mayank and Vijayan, Rohan and
             Akshintala, Venkata S. and Garcia, Juan R. and Durr, Nicholas J.},
  journal = {Medical Image Analysis},
  volume  = {90},
  pages   = {102956},
  year    = {2023},
  doi     = {10.1016/j.media.2023.102956}
}

@article{rau2024simcol3d,
  title   = {SimCol3D -- 3D Reconstruction during Colonoscopy Challenge},
  author  = {Rau, Anita and Bano, Sophia and Jin, Yueming and others},
  journal = {arXiv preprint arXiv:2307.11261},
  year    = {2024}
}

@inproceedings{dowrick2023procedural,
  title     = {Procedurally Generated Colonoscopy and Laparoscopy Data for Improved Model Training Performance},
  author    = {Dowrick, Thomas and Chen, Long and Ramalhinho, Jo{\~a}o and
               Puyal, Juana Gonz{\'a}lez-Bueno and Clarkson, Matthew J.},
  booktitle = {Data Engineering in Medical Imaging (DEMI)},
  pages     = {67--77},
  year      = {2023},
  doi       = {10.1007/978-3-031-44992-5_7}
}

@inproceedings{yang2024depthanything,
  author    = {Yang, Lihe and Kang, Bingyi and Huang, Zilong and Xu, Xiaogang and Feng, Jiashi and Zhao, Hengshuang},
  title     = {Depth Anything: Unleashing the Power of Large-Scale Unlabeled Data},
  booktitle = {Proceedings of the IEEE/CVF Conference on Computer Vision and Pattern Recognition (CVPR)},
  year      = {2024},
  pages     = {10371--10381}
}

@inproceedings{yang2024depthanythingv2,
  author    = {Yang, Lihe and Kang, Bingyi and Huang, Zilong and Zhao, Zhen and Xu, Xiaogang and Feng, Jiashi and Zhao, Hengshuang},
  title     = {Depth Anything V2},
  booktitle = {Advances in Neural Information Processing Systems (NeurIPS)},
  volume    = {37},
  year      = {2024},
  pages     = {21875--21911}
}

@misc{depthanything3,
  author        = {Lin, Haotong and Chen, Sili and Liew, Junhao and Chen, Donny Y. and Li, Zhenyu and Shi, Guang and Feng, Jiashi and Kang, Bingyi},
  title         = {Depth Anything 3: Recovering the Visual Space from Any Views},
  year          = {2025},
  eprint        = {2511.10647},
  archivePrefix = {arXiv},
  primaryClass  = {cs.CV}
}

@misc{yolo26,
  title         = {Ultralytics YOLO26: Unified Real-Time End-to-End Vision Models},
  author        = {Glenn Jocher and Jing Qiu and Mengyu Liu and Shuai Lyu and Fatih Cagatay Akyon and Muhammet Esat Kalfaoglu},
  year          = {2026},
  eprint        = {2606.03748},
  archivePrefix = {arXiv},
  primaryClass  = {cs.CV}
}

@article{shao2022afsfmlearner,
  author  = {Shao, Shuwei and Pei, Zhongcai and Chen, Weihai and Zhu, Wentao and Wu, Xingming and Sun, Dianmin and Zhang, Baochang},
  title   = {Self-Supervised Monocular Depth and Ego-Motion Estimation in Endoscopy: Appearance Flow to the Rescue},
  journal = {Medical Image Analysis},
  volume  = {77},
  pages   = {102338},
  year    = {2022}
}

@inproceedings{cui2024endodac,
  author    = {Cui, Beilei and Islam, Mobarakol and Bai, Long and Wang, An and Ren, Hongliang},
  title     = {EndoDAC: Efficient Adapting Foundation Model for Self-Supervised Depth Estimation from Any Endoscopic Camera},
  booktitle = {Medical Image Computing and Computer Assisted Intervention (MICCAI)},
  year      = {2024},
  pages     = {208--218}
}

@inproceedings{dares2024,
  author    = {Sheikh Zeinoddin, Mona and Lena, Chiara and Qu, Jiongqi and Carlini, Luca and Magro, Mattia and Kim, Seunghoi and De Momi, Elena and Bano, Sophia and Grech-Sollars, Matthew and Mazomenos, Evangelos and Alexander, Daniel C. and Stoyanov, Danail and Clarkson, Matthew J. and Islam, Mobarakol},
  title     = {DARES: Depth Anything in Robotic Endoscopic Surgery with Self-supervised Vector-LoRA of the Foundation Model},
  booktitle = {Computer Vision -- ECCV 2024 Workshops},
  year      = {2024},
  pages     = {1--11}
}

@inproceedings{endofast3r2025,
  author    = {Sheikh Zeinoddin, Mona and Hoque, Mobarak I. and Tandogdu, Zafer and Shaw, Greg L. and Clarkson, Matthew J. and Mazomenos, Evangelos B. and Stoyanov, Danail},
  title     = {Endo-FASt3r: Endoscopic Foundation Model Adaptation for Structure from Motion},
  booktitle = {Medical Image Computing and Computer Assisted Intervention (MICCAI)},
  year      = {2025},
  pages     = {117--126}
}

@article{monopcc,
  author  = {Wang, Zhiwei and Zhou, Ying and He, Shiquan and Li, Ting and Huang, Fan and Ding, Qiang and Feng, Xinxia and Liu, Mei and Li, Qiang},
  title   = {MonoPCC: Photometric-invariant Cycle Constraint for Monocular Depth Estimation of Endoscopic Images},
  journal = {Medical Image Analysis},
  volume  = {102},
  pages   = {103534},
  year    = {2025}
}

@inproceedings{shao2026depth,
  title={Depth Any Endoscopy: Towards Self-Supervised Generalizable Depth Estimation in Monocular Endoscopy},
  author={Shao, Shuwei and Zhu, Kejin and Ma, Shixing and Du, Xinzhe and Zhang, Baochang and Min, Zhe},
  booktitle={Proceedings of the IEEE/CVF Conference on Computer Vision and Pattern Recognition},
  pages={34126--34137},
  year={2026}
}

@article{eigen2014depth,
  title={Depth map prediction from a single image using a multi-scale deep network},
  author={Eigen, David and Puhrsch, Christian and Fergus, Rob},
  journal={Advances in neural information processing systems},
  volume={27},
  year={2014}
}

\end{document}